\documentclass{article}

\usepackage[dblblindworkshop,final]{neurips_2026_ml4ps}

\usepackage[utf8]{inputenc} 
\usepackage[T1]{fontenc}    
\usepackage{hyperref}       
\usepackage{url}            
\usepackage{booktabs}       
\usepackage{amsfonts}       
\usepackage{nicefrac}       
\usepackage{microtype}      
\usepackage{xcolor}         

\usepackage{tikz} 
\usepackage{amsmath}
\usepackage{amssymb}
\usepackage{amsthm}
\usepackage{subcaption} 
\RequirePackage{algorithm}
\RequirePackage{algorithmic}

\usepackage{graphicx}
\usepackage{multirow}
\usepackage{wrapfig}
\usepackage{todonotes}
\usepackage{enumitem}
\usepackage{todonotes}
\usepackage{siunitx}
\usepackage{caption}
\usepackage{authblk}
\usepackage{textcomp}
\usepackage{enumitem}
\usepackage{aas_macros} 
\newif\ifreviewnotes
\reviewnotesfalse            

\providecommand{\sdssion}[2]{#1\,\textsc{\lowercase{#2}}}
\theoremstyle{plain}

\theoremstyle{definition}

\theoremstyle{remark}

\usepackage[compact]{titlesec}

\titlespacing{\section}{0pt}{1ex}{1ex}
\titlespacing{\subsection}{0pt}{1ex}{0.5ex}
\titlespacing{\subsubsection}{0pt}{0.8ex}{0.5ex}

\title{Faithful Reconstruction of Spectral Line Features in Neural Codecs for Astronomical Foundation Models}

\author{%
  \textbf{Anagh Pandya}$^{1,6}$, \textbf{Anirban Samaddar}$^{1,4}$, \textbf{Aidan Simpson}$^{2,4}$,
  \textbf{Zhongyuan Zhang}$^{2,4}$, \textbf{Alexander~P.~Ji}$^{2,4}$, \textbf{Michael Maire}$^{2,5}$, \textbf{Aggelos K. Katsaggelos}$^{7,4}$, \textbf{Sandeep Madireddy}$^{1,4}$,  
  \textbf{Aleksandra \'Ciprijanovi\'c}$^{3,2,4}$
  
  $^1$Mathematics and Computer Science Division, Argonne National Laboratory,
  $^2$Department of Astronomy and Astrophysics, University of Chicago, 
  $^3$Scientific Computing Division, Fermi National Accelerator Laboratory, 
  $^4$NSF-Simons AI Institute for the Sky (SkAI), 
  $^5$Department of Computer Science, University of Chicago,
  $^6$Department of Computer Science, University of California, Los Angeles,
  $^7$Department of Electrical and Computer Engineering, Northwestern University
}

\begin{document}

\maketitle

\begin{abstract}
Autoencoders that compress astronomical spectra into compact latent
tokens are a key building block for multimodal foundation models. Still,
standard reconstruction objectives tend to smooth over the narrow emission lines that carry most of the information about the underlying physics. In this study, we show that quantization in state-of-the-art convolutional spectrum autoencoders worsens emission line reconstruction. We propose architectures trained with an inverse-variance-weighted Gaussian likelihood that respects flux noise and masks, augmented with two line-targeting terms --- an unsupervised peak and a supervised line
loss---that explicitly penalize errors at emission lines. Using Sloan Digital Sky Survey (SDSS) spectra, we evaluate our approach for emission-line reconstruction and downstream galaxy property prediction. We demonstrate that our approach significantly improves performance with fewer training steps in line reconstruction (up to $\sim 73\%$) and downstream property prediction tasks over the state-of-the-art baseline. Furthermore, adding interpretability, we show that our model contains emission line signatures in the latent space.

\end{abstract}

\section{Introduction}
Spectroscopy is an important tool for modern astronomy. It
allows astronomers to infer physical and chemical properties of distant
astronomical objects from the spectra of the emitted light. Emission lines are especially important because their strength and position within the spectra reveal information about chemical composition, ionization, and other physical conditions. Modern astronomical surveys generate a massive amount of data, motivating machine learning (ML) methods that can learn useful representations of this information.

Autoencoders have already been explored for learning compact representations of galaxy spectra~\cite{PSP2020,TAW2022,IC2023,NNL2026} and enabling efficient spectral reconstruction, analysis, and anomaly detection. In~\cite{SPENDER1}, authors advanced the approach with a specifically designed architecture that combines a convolutional encoder with an explicit redshift transformation after the decoder, which allows the model to utilize the entire spectrum for galaxies at all redshifts. They further refine the approach in~\cite{SPENDER2} to include two additional loss terms, which link latent-space distances to data-space distances, which leads to a truly redshift-invariant, non-degenerate latent space. Similar approaches have also been applied to stellar spectra, including for data generation, stellar activity characterization and anomaly detection~\cite{GB2025,XG2022,SUZ2026}. Together, these studies demonstrate the ability of autoencoder-based models to provide compact, nonlinear representations of astronomical spectra while retaining physically relevant spectral information.

More recently, multimodal foundation models~\cite{AstroCLIP2024,Parker_2024,parker2025aion1omnimodalfoundationmodel} enabled astronomers to combine different modalites of data  
from images to
spectra by tokenizing them into a shared representation space. The frozen representation space is then used in self-supervised pretraining of multimodal foundation models \cite{parker2025aion1omnimodalfoundationmodel} to enable cross-modal generation, for example from galaxy images (inexpensive) to spectra (expensive). Additionally, the shared representation space improves downstream tasks such as predicting physical properties for galaxies and stars. Astro-CLIP~\cite{AstroCLIP2024}, and more recently AION-1 omnimodal foundation model for astronomy~\cite{parker2025aion1omnimodalfoundationmodel} include a spectrum codec
that encodes spectra into a discrete latent shared with the other modalities like photometry and/or images. We find that AION-1 encoder recovers emission-line positions well but not their intensities. 
Furthermore, to the best of our knowledge, no study has focused on high-precision reconstruction of \textit{emission lines} in particular, despite their critical role in accurately characterizing the physical properties of stars and galaxies from the spectra.

In this study, we investigate the impact of compression in the state-of-the-art AION-1 spectra autoencoder~\cite{parker2025aion1omnimodalfoundationmodel} on the accurate reconstruction of emission lines and its implications for downstream scientific tasks.
To this end, our contributions are as follows:
\vspace{-0.1cm}
\begin{itemize}[noitemsep,leftmargin=*]
    \item We study the effect of compression in modern autoencoder architectures and propose architectures and loss functions for more accurate reconstruction of spectral emission lines.
    \item Our approach significantly improves emission-line reconstruction and downstream prediction of physical properties, compared to the baseline, on the Sloan Digital Sky Survey (SDSS) spectra.
    \item Our autoencoder captures emission line signatures in the latent space, adding interpretability to accurate spectral reconstruction.  
\end{itemize}
\vspace{-0.3cm}

\section{Methods}
\label{sec:methods}
In this section, we describe the autoencoders explored in this study. Motivated by astronomical foundation model AION-1~\cite{parker2025aion1omnimodalfoundationmodel}, we consider the ConvNeXt-V2 \cite{woo2023convnextv2codesigningscaling} class of autoencoders. We focus on information flow through the autoencoder's bottleneck layer and how it affects reconstruction accuracy and downstream tasks. Appendix~\ref{sec:arichitecture} includes the details of the neural network architectures.  

\begin{figure}[bht!]
  \centering
  \includegraphics[width=\linewidth]{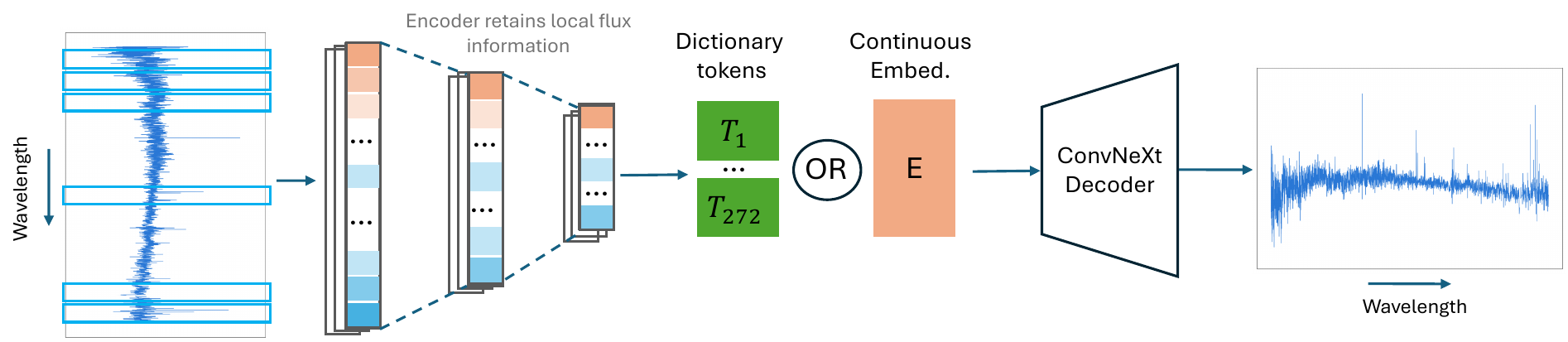}
  \caption{Schematic of the CNN architecture used to encode spectra data into either discrete (AION codec) or continuous tokens and a decoder to reconstruct the input spectrum. ConvNeXt-V2 encoder retains local flux information along the wavelength dimension.}
  \label{fig:cnn}
\end{figure}

\textbf{Non-Quantized Model.} We follow the architecture of the AION spectrum autoencoder \cite{parker2025aion1omnimodalfoundationmodel},
which uses a ConvNeXt-V2 autoencoder with a lookup-free quantizer \cite{yu2024languagemodelbeatsdiffusion} applied in the bottleneck layer. To preserve information and speed up training, we remove the quantization layer and train a vanilla non-quantized autoencoder from scratch. 
The architecture is illustrated in Fig.~\ref{fig:cnn}-- our model retains the multi-stage ConvNeXt-V2 architecture of the AION-1 spectrum autoencoder, differing only in that the quantization layer is omitted entirely. Thus, tokens pass through as continuous vectors rather than being mapped to a discrete codebook.
The decoder mirrors the encoder and reconstructs the spectrum from the latent tokens. Note that, in the absence of a global pooling layer, the ConvNeXt encoder preserves the local flux information along the wavelength of a spectrum. 

\textbf{FLARE: a resolution- and supervision-augmented codec.}
Building on the non-quantized autoencoder — a 4-stage ConvNeXt-V2 encoder/decoder with 32× downsampling (272 tokens at 25.6 \r{A} per token) — we train a variant, a Fine-resolution, Line-Aware Encoder (FLARE), aimed specifically at improving the quality of the continuous tokens for downstream emission-line extraction, rather than reconstruction fidelity alone. The model changes the convolutional resolution by removing one downsampling stage from both the encoder and decoder. FLARE drops to a 3-stage encoder — one fewer halving of the activations — which cuts the downsampling factor to 16×, doubling the token count and halving each token's pooling window to 12.8 \r{A}. The decoder is changed symmetrically so the architecture stays consistent end-to-end.

\textbf{Loss functions.}
Following the AION model \cite{parker2025aion1omnimodalfoundationmodel}, we train the autoencoders with a reconstruction loss $\mathcal{L}_{\mathrm{recon}}$, which includes an inverse-variance-weighted Gaussian likelihood loss function. For each spectrum, we only calculate the loss using the valid wavelengths filtered by the reliability mask (see Sec.~\ref{sec:data}). Similar to the AION codec training, we add a binary cross-entropy (BCE) loss to $\mathcal{L}_{\mathrm{recon}}$ for accurate prediction of the reliability mask. To further augment the training, we also include an additional $\mathcal{L}_{\mathrm{peak}}$ peak loss and a line loss $\mathcal{L}_{\mathrm{line}}$ term. The peak loss promotes accurate reconstruction at wavelengths where the flux significantly exceeds (>3$\sigma$) a locally estimated continuum (a rolling median), so that reconstruction accuracy is not sacrificed at statistically significant emission-line peaks. The line loss augments prior information about the emission lines by promoting accuracy around the redshift-adjusted emission line wavelengths. The networks are trained using the combined loss equation:
\begin{equation}
    \mathcal{L} = \mathcal{L}_{\mathrm{recon}} + \lambda_\mathrm{peak}\mathcal{L}_{\mathrm{peak}} + \lambda_\mathrm{line}\mathcal{L}_{\mathrm{line}}, \nonumber
\end{equation}
where $\lambda_\mathrm{peak}=0.5$ and $\lambda_\mathrm{line}=1.0$ are peak loss and line loss weights, respectively. Appendix \ref{sec:training} includes the details about the loss functions.



\section{Experiments}\label{sec:experiments}

In this section, we compare the accuracies of the proposed autoencoders in Sec~\ref{sec:methods} in encoding galaxy spectra and downstream regression tasks using the Sloan Digital Sky Survey (SDSS)~\cite{SDSS2000} dataset. Appendix~\ref{sec:data} provides the details about the data and the experiments.

\subsection{Reconstruction accuracy}

Table~\ref{tab:line_recon} summarizes the summed $\chi^2$ error over all emission lines (see Table~\ref{tab:sdss_lines}\footnote{The full list of lines can be found in: \url{https://classic.sdss.org/dr6/algorithms/linestable.php}})  across the test set. We observe that the non-quantized model trained just with $\mathcal{L}_\mathrm{recon}$, which differs from AION only in its continuous latent tokens, performed significantly better than the pretrained AION spectra autoencoder. The FLARE model with more latent tokens outperforms other models. This is perhaps due to the higher resolution of the receptive field enabled by lowering the pooling window from the baseline architecture. Furthermore, adding the two extra loss terms and incorporating explicit line information has improved the accuracy of the non-quantized model but not for the FLARE model. Table~\ref{tab:nonquant}-\ref{tab:flare-noextra} shows the individual line-wise error analysis of the five competing models.
Fig.~\ref{fig:spectrum_reconstruction} shows an example spectrum reconstruction with the quantized pretrained AION and the non-quantized model. The zoomed-in part of the plot shows that the non-quantized model reconstruction agrees better with the real spectrum than the pretrained AION model.

\begin{table}[htb!]
  \centering
  \begin{tabular}{l r r r r r}
    \toprule
    Model & \texttt{median} \(\downarrow\) & \texttt{mean} \(\downarrow\)
           \\
    \midrule
    Pretrained AION            & 10.6 & 54.5  \\
    Non-Quantized (loss: $\mathcal{L}_\mathrm{recon}$)   & 8.3 & 33.9 \\
    Non-Quantized (loss: $\mathcal{L}$) & 5.2 & 29.0 \\
    FLARE (loss: $\mathcal{L}_\mathrm{recon}$)     & \textbf{0.6} & \textbf{14.3} \\
    FLARE (loss: $\mathcal{L}$)    & 0.7 & \textbf{14.3}  \\
    \bottomrule
  \end{tabular}
  \vspace{0.1cm}
\caption{Comparison of model performance for the emission line reconstruction task. All numbers are $\chi^2$ summed over the entire window. The FLARE autoencoder trained just with reconstruction loss outperforms all other models for emission-line reconstruction.}
  \label{tab:line_recon}
  \end{table}
    








\subsection{Downstream tasks}

In this section, we compare the quality of the latent encoding from the competing models on five downstream tasks. We consider four galaxy properties for the downstream regression (stellar mass, star formation rate (SFR), SFR-to-mass ratio, metallicity), and BPT classification~\footnote{Classifying galaxies based on their emission-line ratios to distinguish star-forming galaxies from active galactic nuclei and other ionization mechanisms~\cite{BPT1981,KG2006}.}. For our analysis, we use publicly available datasets \footnote{\url{https://data.sdss.org/datamodel/files/SPECTRO_REDUX/galSpecExtra.html}} for scalar galaxy properties and cross-match them with the appropriate SDSS spectra. For each of the four regression tasks, we train a two-layer MLP with mean-squared-error (MSE) loss that takes the encoded features from an input spectrum and outputs a scalar. The MLP is trained on the codec encoder's training split and evaluated on a held-out test split consisting of spectra the encoder never saw during pretraining. For the classification task (BPT class), we train an MLP of the same architecture with a class-weighted cross-entropy loss over five output logits, using the same train/test split.
Table~\ref{tab:downstream} shows the $R^2$ metric for the models on the downstream regression tasks. All trained models outperform the pretrained AION codec on all tasks. For most tasks, the non-quantized models outperform the FLARE model except for BPT classification, perhaps indicating that biasing the autoencoder towards line reconstruction might lead to suboptimal downstream performance.




\begin{table}[hbt!]
  \centering
  \resizebox{\textwidth}{!}{
  \begin{tabular}{l r r r r r}
    \toprule
    Model & Stellar mass & SFR
          & SFR-to-mass & Metallicity
          & BPT class (acc.) \\
    \midrule
    Pretrained AION            & 0.8843 & 0.6642 & 0.7313 & 0.4802 & 0.6564 \\
    Non-Quantized (loss: $\mathcal{L}_\mathrm{recon}$)              & \textbf{0.9246} & \textbf{0.7123} & \textbf{0.7636} & 0.5303 & 0.6812 \\
    Non-Quantized (loss: $\mathcal{L}$) & 0.9166 & 0.682 & \textbf{0.7636} & \textbf{0.543} & 0.6800  \\
    FLARE (loss: $\mathcal{L}_\mathrm{recon}$)     & 0.9084 & 0.6845 & 0.7560 & 0.5272 & 0.6777 \\
    FLARE (loss: $\mathcal{L}$)    & 0.9157 & 0.6975 & 0.7557 & 0.5261 & \textbf{0.6989} \\
    \bottomrule
  \end{tabular}}
  \vspace{0.1cm}
  \caption{Comparison of model performance on each downstream prediction task. Regression entries are $R^2$ (\(\uparrow\)); BPT class is classification accuracy (\(\uparrow\)). All trained models outperform the pretrained AION codec. For most tasks, the non-quantized model outperforms the other models.}
  \label{tab:downstream}

\end{table}

\subsection{Model interpretability with latent space visualization}
\begin{figure}
    \centering
    \includegraphics[width=0.77\linewidth]{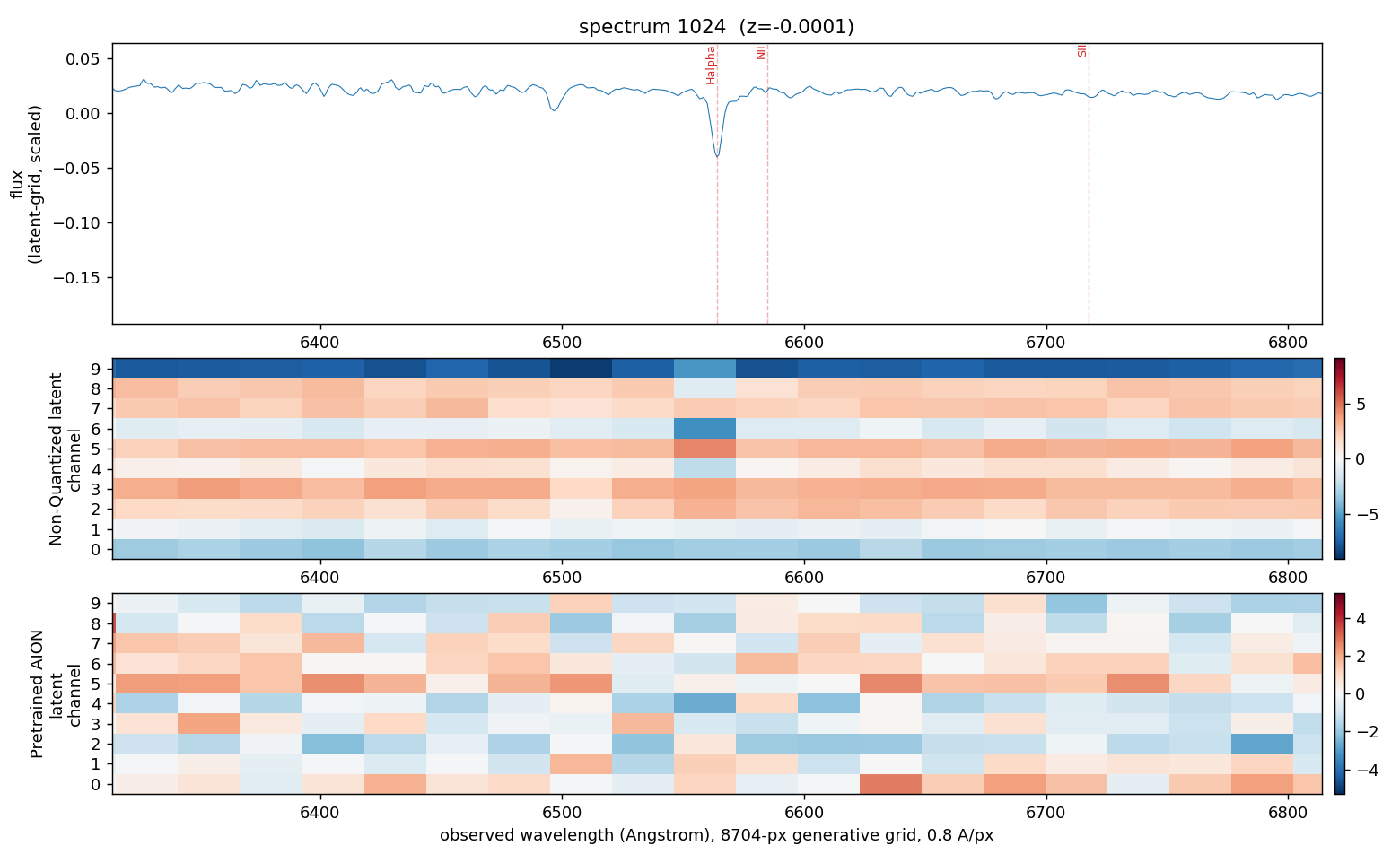}
    \caption{Latent space visualization of the non-quantized and pretrained quantized AION codecs. The plot shows that the quantized model retains much less information compared to the non-quantized model across wavelengths. Additionally, the non-quantized codec shows an imprint of the visible emission line in the latent features.}
    \label{fig:latent_analysis}
\end{figure}

To assess models' interpretability and their ability to correctly capture emission line information, in this section, we visualize the autoencoders' latent space. All autoencoders use ConvNeXt-V2 blocks that extract features from the input spectrum while maintaining their relative positions in the wavelength axis (Fig. 2 in \cite{woo2023convnextv2codesigningscaling}). Fig.~\ref{fig:latent_analysis} visualizes the latent features for an example SDSS spectrum focusing on three emission lines for the non-quantized and pretrained AION models. We plot the 10 channels of the 272 latent tokens as heatmaps (vertically), each token representing the spectrum flux in a wavelength block of size 25.6 \r{A} (horizontally). We observe that the non-quantized codec retains significantly more information in the latent space than the pretrained AION codec. In addition, the non-quantized model captures the visible emission line in the correct wavelength block in the latent space. 


\section{Discussion}
\label{sec:discussion}

To solve the problem of line reconstruction, we explored removing the quantization layer to preserve more information in the form of continuous embeddings. We propose architecture variants as well as extra loss terms 
focused on improving reconstruction at emission lines.
We train our methods on SDSS spectra and compare them with the AION-1 spectra encoder on spectral emission line reconstruction and downstream galaxy property prediction tasks.
Our experiments show that the non-quantized and FLARE models achieve 37.7\% and 73.8\% improvements, respectively, over the AION encoder in mean reconstruction error on the emission lines, with $\sim 93\%$ fewer training steps.
We also note that the non-quantized and FLARE models both outperform the pretrained AION encoder on every downstream task and that the non-quantized models outperform the FLARE models on every task except BPT class, despite the FLARE model achieving much better emission line reconstruction.
Future work may entail training these models on both SDSS and DESI since the AION encoder was trained on multiple datasets. Moreover, 
another future direction may include training an adapter and finetuning the AION-1 transformer model using continuous spectra embeddings to enable multimodal modeling.

\begin{ack}

We gratefully acknowledge the support of the NSF-Simons
AI Institute for the Sky (SkAI) via grants NSF AST-2421845
and Simons Foundation MPS-AI-00010513. A.S. was partially supported with funding from the Margot and Tom Pritzker Foundation and the University of Chicago Data Science Institute.

The research was done during an internship at Argonne National Laboratory
as a part of the Science Undergraduate Laboratory Internship (SULI)
program. The computations were enabled by the computational resources of
the Argonne Leadership Computing Facility, a DOE Office of Science User
Facility supported under Contract DE-AC02-06CH11357, and the Laboratory
Computing Resource Center (LCRC) at Argonne National Laboratory.

This work was produced by Fermi Forward Discovery Group, LLC under Contract No. 89243024CSC000002 with the U.S. Department of Energy, Office of Science, Office of High Energy Physics. Publisher acknowledges the U.S. Government license to provide public access under the DOE Public Access Plan DOE Public Access Plan
(\url{http://energy.gov/downloads/doe-public-access-plan}).
\end{ack}


\bibliographystyle{abbrv}
\bibliography{gen_model.bib}


\appendix



\renewcommand{\thefigure}{A.\arabic{figure}}
\renewcommand{\thetable}{A.\arabic{table}}
\renewcommand{\thealgorithm}{A.\arabic{algorithm}}
\setcounter{section}{0}
\setcounter{figure}{0}
\setcounter{table}{0}
\setcounter{algorithm}{0}

\section{Architecture details}
\label{sec:arichitecture}
\subsection{Non-quantized model}
The encoder has depths (3, 3, 27, 3) with channel widths that expand 64→128→256→512 across the four stages; each stage after the first includes a strided layer that halves the wavelength resolution, giving a total downsampling factor of 32×. Applied to the 8,704-pixel input spectrum at the codec's native 0.8 Å/pixel resolution, this yields 272 output tokens, each pooling a 25.6 Å window of the original spectrum. The decoder mirrors the encoder with a symmetric stack of upsampling stages, reconstructing the token sequence back to the full 8,704-pixel grid, with a final output head producing both the reconstructed flux and a mask-reliability prediction per pixel.

\subsection{FLARE model}
The encoder and decoder are reduced from four stages to three (depths 3, 9, 3; encoder channel widths 128, 256, 512; decoder widths 256, 128, 2, with the final decoder channel splitting into a flux output and a mask-reliability output). 
This changes the convolutional resolution by removing one downsampling stage from both the encoder and decoder. The non-quantized baseline uses a 4-stage ConvNeXt-V2 encoder (depths (3,3,27,3), dims 64→128→256→512), where each stage after the first includes a strided layer that halves the wavelength resolution, giving a total downsampling factor of 32× (272 tokens over the 8,704-pixel input grid, each token pooling a 25.6 \r{A} window at the codec's 0.8 \r{A}/pixel resolution). This drops to a 3-stage encoder (depths (3,9,3), dims 128→256→512) — one fewer halving — which cuts the downsampling factor to 16×, doubling the token count to 544 and halving each token's pooling window to 12.8 \r{A}. The decoder is changed symmetrically (3 upsampling stages instead of 4) so the architecture stays consistent end-to-end.

\section{Data and Experimental details}\label{sec:data}

In this work we use galaxy spectra from the Sloan Digital Sky Survey (SDSS)~\cite{SDSS2000}, and which are included in Multimodal Universe datasets~\cite{MMU2024} which are used to train AION-1 foundation model. Each galaxy spectrum includes information about the observed-frame flux density per unit wavelength, inverse standard deviation, and a per-pixel mask. The preprocessing and interpolation of the spectra is done as in~\cite{parker2025aion1omnimodalfoundationmodel}, such that the final data used by the encoder includes spectra with $8704$ points covering $3500-10462.4$\r{A} at 0.8\r{A} spacing, as well as their inverse standard deviations i.e., dimension of our input data is $x \in \mathbb{R}^{B\times2\times8704}$, where $B$ is the batch size. The masks are used in the binary-cross-entropy (BCE) loss (see Appendix~\ref{sec:training}) in the $\mathcal{L}_\mathrm{recon}$.
We train the models on 100k SDSS spectra\footnote{\url{https://huggingface.co/datasets/MultimodalUniverse/sdss}}, and split the dataset 98\%/2\% between training and test. We evaluate the trained autoencoders on their ability to reconstruct spectra around emission lines and on the accuracy of their latent-space encoding in downstream regression tasks. As the baseline, we compare all models with the pretrained AION spectra encoder \cite{parker2025aion1omnimodalfoundationmodel}. Appendix~\ref{sec:training}-\ref{sec:metrics} contains the details about training and the evaluation metrics. The code used to produce these results can be found in our GitHub repo\footnote{Link to the repo will be provided in the accepted version.}. We evaluated results after $15000$ training steps with $\sim2.5$ hrs training time on a single NVIDIA A100-SXM4-40GB GPU.

\section{Training details}
\label{sec:training}
We used the AdamW optimizer (learning rate $10^{-4}$, constant learning
rate, gradient norm clipped to 1.0) for 10 epochs, with a batch size of 64,
on an 98\%/2\% train/test split. Training was checkpointed, and we
report results from the step-15000 checkpoint. For reconstruction loss, we
used the following loss function:

\[
\mathcal{L}_{\mathrm{recon}}
=
\frac{1}{N}
\sum_{i=1}^{N}
(1-m_i)\,\mathrm{ivar}_i
\left(f_i-\hat{f}_i\right)^2
+
\lambda_{\mathrm{BCE}}\mathcal{L}_{\mathrm{BCE}}.
\]

Here, $i$ indexes every pixel in the batch (flattened across spectra and
wavelength, with $i=1,\ldots,N$); $f_i$ is the observed flux at that pixel
and $\hat{f}_i$ is the codec's reconstructed flux there; $\mathrm{ivar}_i$
is the inverse variance of the observed flux (the per-pixel noise weight---
large for precisely measured pixels, small for noisy ones); and $m_i$ is a
bad-pixel mask, equal to 1 where the data is flagged unreliable and 0
otherwise, so that $(1-m_i)$ zeroes out masked pixels entirely. The product
$(1-m_i)\mathrm{ivar}_i$ is therefore the effective weight on pixel $i$:
zero if masked, and otherwise proportional to how trustworthy that
measurement is.

Beyond the baseline reconstruction objective (inverse-variance-weighted MSE
plus a mask-reliability BCE term), we tested one additional loss term for
the non-quantized codec: a dimensionless, S/N-gated fractional peak-error
term $\mathcal{L}_{\mathrm{peak}}$, which penalizes the percent error
at pixels where the observed flux exceeds the local continuum by more than
$3\sigma$. This term exists because the base reconstruction loss is
inverse-variance weighted, and $\mathrm{ivar}$ is clipped at 100---so the
brightest pixels are systematically under-weighted relative to their true
brightness, causing the codec to undershoot line peaks. It is
mathematically expressed as follows:

\[
\mathcal{L}_{\mathrm{peak}}
=
\frac{1}{\sum_i g_i}
\sum_i
g_i
\left(
\frac{\hat{f}_i-f_i}
{f_i-f_i^{\mathrm{cont}}+\epsilon}
\right)^2,
\]

where $f_i^{\mathrm{cont}}$ is a 101-pixel moving-median continuum estimate,
$\epsilon=10^{-3}$, and the gate restricts the sum to pixels with real
excess flux above the noise:

\[
g_i
=
\mathbb{I}
\left[
(f_i-f_i^{\mathrm{cont}})
\sqrt{\mathrm{ivar}_i}
>
3
\right]
(1-m_i).
\]

Here, $\mathbb{I}(\cdot)$ is the indicator function. We use a loss weight $\lambda_\mathrm{peak}=0.5$.

We also add a supervised line loss $\mathcal{L}_\mathrm{line}$: 

\begin{align}
\lambda_{b,l} &= \lambda_l(1+z_b) \nonumber \\
y_{b,l} &= \log_{10}\!\Big(\textstyle\sum_{i\in C}f_{b,i}-\kappa_{b,l}\Big), \quad \kappa_{b,l} = \operatorname{median}_{i\in\Phi} f_{b,i} \nonumber \\
\hat{y}_{b,l} &= g_\theta\big(h_b[p_{b,l}\pm3],\, s_b\big), \quad p_{b,l} = \left\lfloor \tfrac{\lambda_{b,l}-\lambda_\mathrm{min}}{\Delta_{\text{tok}}} \right\rceil \nonumber \\
\mathcal{L}_{\text{line}} &= \frac{1}{|\Omega|}\sum_{(b,l)\in\Omega} H_\delta\big(\hat{y}_{b,l}-y_{b,l}\big) \nonumber
\end{align}
where $\lambda_l$ is the rest-frame wavelength (from Table~\ref{tab:sdss_lines}) of emission line $l$ and $z_b$ is the redshift of spectrum $b$;
$f_{b,i}$ is the observed flux at pixel $i$; $C$ and $\Phi$ are the core and flank pixel windows around
the line (core = within $\pm 2$ pixels  of the line center, flank = the remaining pixels within
$\pm 7$), so $\kappa_{b,l}$ is a robust local continuum estimate and $y_{b,l}$ is the
(supervised) target log integrated line flux measured directly from the input; $h_b\in\mathbb{R}^{D\times P}$
is the encoder's token grid ($D=$ embedding dim, $P=$ number of tokens) and $p_{b,l}$ is the token index
nearest the line's observed wavelength, calculated using the starting wavelength $\lambda_\mathrm{min}$ and the wavelength coverage $\Delta_{\text{tok}}$ per token; $g_\theta$ is a small shared MLP that takes the
$\pm 3$ tokens around $p_{b,l}$ plus the per-spectrum flux-scale $s_b$ and predicts
$\hat{y}_{b,l}$; $\Omega$ is the set of (spectrum, line) pairs passing a detection gate (peak flux exceeds
$5$ times the median inverse variance over the window); and $H_\delta$ is the Huber loss with threshold $\delta = 1.0$.

Instead of only
grading the model on how well it reconstructs the whole spectrum, which
indirectly targets accurate line reconstruction, the line loss term grades it
specifically on the lines. For any emission line, the
model looks at just the handful of tokens sitting at that line's known
position (calculated from the galaxy's redshift), runs them through a small
predictor, and tries to guess how bright that line actually is. That
reconstruction gets compared to the real measured brightness, and the
model is penalized for getting it wrong. The goal is to help the model
focus exclusively on the emission lines themselves. It accomplishes this
by directly rewarding the tokens for encoding recoverable line-flux
information. 

\section{Evaluation metrics}
\label{sec:metrics}

The data used in this study were obtained from the Sloan Digital Sky Survey
(SDSS). To evaluate emission-line reconstruction, we considered each emission line individually (see Table~\ref{tab:sdss_lines}). For each line, we computed a weighted
reconstruction error over an 11-pixel window ($\pm 5$ pixels) centered on
the line's redshifted wavelength:
\begin{equation}
  \chi^2 = \sum_i w_i \left(f_i-\hat{f}_i\right)^2 , \nonumber
  \label{eq:chi2}
\end{equation}
where $f_i$ and $\hat{f}_i$ denote the observed and reconstructed fluxes,
respectively, and $w_i$ represents the inverse-variance weight for each
pixel. The inverse-variance weights were capped at 100 to prevent
individual high-S/N pixels from disproportionately dominating the
reconstruction error. 

For downstream task evaluation, we considered five
astrophysical quantities: logarithmic stellar mass, $\log(M_*)$;
logarithmic total star formation rate, $\log(\mathrm{SFR})$, also derived
from the posterior median; logarithmic specific star formation rate,
defined as
 $ \log(\mathrm{sSFR}) = \log\!\left( \mathrm{SFR} / M_* \right),
  \label{eq:ssfr}
$
and gas-phase oxygen abundance, $12 + \log(\mathrm{O/H})$, which serves as
a measure of gas-phase chemical metallicity. Finally, we examined the BPT
(Baldwin--Phillips--Terlevich) emission-line diagnostic classification,
which measures what ionization source dominates a galaxy's emission lines.
For each encoder under evaluation, we extracted its corresponding token
representations and used these representations as inputs to a simple
single-hidden-layer multilayer perceptron (MLP). This MLP (128 units,
ReLU, dropout 0.3) is trained per regression target (MSE loss, Adam
$\mathrm{lr}=10^{-3}$, 1000 epochs) and, with a softmax head and
class-balanced cross-entropy, for BPT classification. We report $R^2$ on
the held-out set for regression and accuracy/macro-F1 for classification.
The MLP was trained to predict the selected astrophysical quantities from
the encoder representations, allowing us to evaluate how effectively the
representations preserve information relevant to downstream scientific
tasks. We selected these five galaxy properties spanning both
continuum-driven (redshift, stellar mass) and emission-line-driven (SFR,
specific SFR, gas-phase metallicity) physical origins, so that probe
performance jointly reflects whether tokens preserve continuum shape and
line-ratio information rather than either alone. Metallicity in particular
is the target most directly downstream of line-flux reconstruction
quality, connecting these probes to our core evaluation goal.

\begin{figure}
  \centering
  \begin{tikzpicture}

    \node[
      anchor=south west,
      inner sep=0
    ] (spectrum) at (0,0) {
      \includegraphics[width=\linewidth]{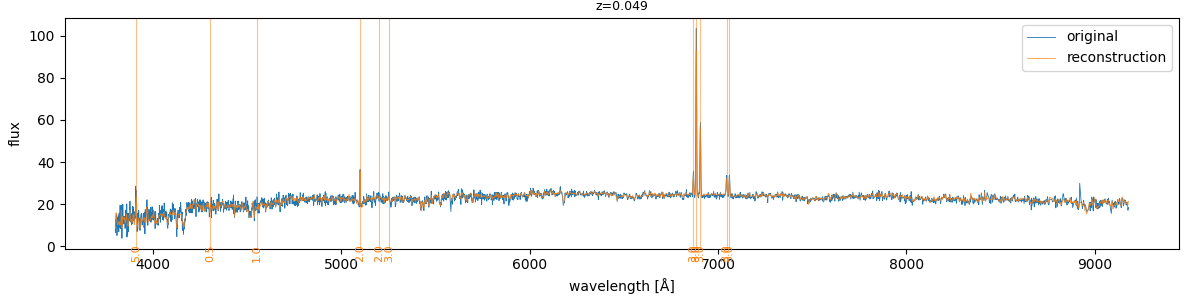}
    };

    \draw[thick] (7.5,1.0) rectangle (9.0,2.2);

    \node[
      anchor=south west,
      inner sep=5pt,
      draw,
      fill=white,
      line width=0.8pt
    ] (zoom) at (5.5,2.8) {
      \begin{tabular}{cc}
        {\small\textbf{ \small\sffamily\bfseries Non-quantized}} &
        {\small\textbf{ \small\sffamily\bfseries AION-1}} \\[3pt]

        \includegraphics[width=0.26\linewidth]{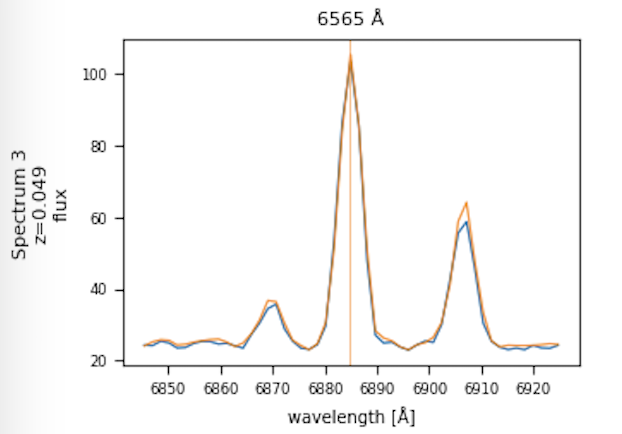}
        &
        \includegraphics[width=0.26\linewidth]{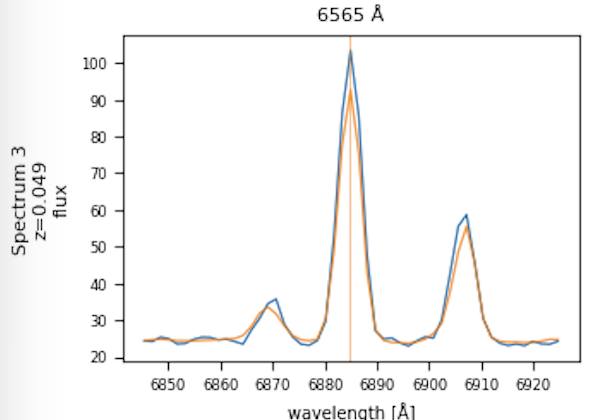}
      \end{tabular}
    };

    \draw[thick] (7.5,2.2) -- (zoom.south west);
    \draw[thick] (9.0,2.2) -- (zoom.south east);

  \end{tikzpicture}

  \caption{Example spectrum reconstruction. The observed spectrum is shown
  in blue and the reconstruction in orange, with emission lines indicated
  by vertical orange lines. The magnified inset highlights a representative
  emission-line region, comparing the non-quantized model (left) and the
  AION-pretrained encoder (right).}
  \label{fig:spectrum_reconstruction}
\end{figure}

\begin{table}
\centering
\caption{Reference wavelengths, in vacuum, used for line identification in the
SDSS spectra. We are focusing on the emission lines that have non-zero weights and are within the wavelength range of the SDSS spectra.
}
\label{tab:sdss_lines}
\begin{tabular}{l r r r}
\toprule
Species & $\lambda_{\mathrm{vac}}$ (\AA) & \multicolumn{2}{c}{Weight} \\
\cmidrule(lr){3-4}
        &                                & Galaxy & Quasar \\
\midrule
\sdssion{Mg}{II}                   & 2799.117 & 1.0 & 8.0 \\
\sdssion{O}{II}                    & 3727.092 & 5.0 & 1.0 \\
H$\delta$                          & 4102.89  & 0.5 & 2.0 \\
H$\gamma$                          & 4341.68  & 1.0 & 3.0 \\
H$\beta$                           & 4862.68  & 2.0 & 4.0 \\
\sdssion{O}{III}                   & 4960.295 & 2.0 & 2.0 \\
\sdssion{O}{III}                   & 5008.240 & 3.0 & 2.0 \\
\sdssion{N}{II}                    & 6549.86  & 3.0 & 0.0 \\
H$\alpha$                          & 6564.61  & 8.0 & 8.0 \\
\sdssion{N}{II}                    & 6585.27  & 3.0 & 0.0 \\
\sdssion{S}{II}                    & 6718.29  & 3.0 & 0.0 \\
\sdssion{S}{II}                    & 6732.67  & 3.0 & 0.0 \\
\bottomrule
\end{tabular}
\end{table}

\begin{table}[htbp]
  \centering
  \caption{Per-line reconstruction on the SDSS test set
           (non-quantized spectrum encoder).}
  \label{tab:nonquant}
  \small
  \begin{tabular}{l r r r r r r r}
    \toprule
    Line & $\lambda_{\mathrm{rest}}$ (\AA) & $N$ & Median & Mean
         & 90th pct. & 99th pct. & Median/pix \\
    \midrule
    Mg\,\textsc{ii}  & 2799 & 194   & 6.5  & 7.9   & 14.5 & 23.7   & 0.6  \\
    {}[O\,\textsc{ii}]  & 3727 & 1347  & 8.8  & 40.7  & 29.7 & 606.9  & 0.8  \\
    H$\delta$        & 4103 & 1847  & 6.9  & 12.8  & 16.1 & 100.7  & 0.6  \\
    H$\gamma$        & 4342 & 1841  & 7.0  & 13.0  & 18.2 & 101.3  & 0.6  \\
    H$\beta$         & 4863 & 1826  & 7.6  & 19.7  & 20.5 & 98.5   & 0.7  \\
    {}[O\,\textsc{iii}] & 4960 & 1826  & 7.5  & 24.2  & 19.0 & 133.4  & 0.7  \\
    {}[O\,\textsc{iii}] & 5008 & 1827  & 8.1  & 74.7  & 21.4 & 1089.8\rlap{$^{\dagger}$} & 0.7 \\
    {}[N\,\textsc{ii}]  & 6550 & 1645  & 8.9  & 14.7  & 20.4 & 114.5  & 0.8  \\
    H$\alpha$        & 6565 & 1643  & 11.3 & 126.5 & 76.1 & 2607.8\rlap{$^{\dagger}$} & 1.0 \\
    {}[N\,\textsc{ii}]  & 6585 & 1638  & 10.4 & 23.7  & 27.3 & 127.3  & 0.9  \\
    {}[S\,\textsc{ii}]  & 6718 & 1606  & 8.8  & 14.9  & 19.2 & 79.2   & 0.8  \\
    {}[S\,\textsc{ii}]  & 6733 & 1604  & 9.0  & 14.7  & 21.2 & 84.5   & 0.8  \\
    \midrule
    All lines        &      & 18844 & 8.3  & 33.9  & ---  & ---    & 0.75 \\
    \bottomrule
  \end{tabular}

  \vspace{0.5em}
  \begin{minipage}{0.95\linewidth}
  \footnotesize
  \textit{Notes.} $\chi^2 = \sum (f - \hat{f})^2 \cdot w$ summed over an
  11-pixel window (half-width 5\,px) centered on the redshifted line
  wavelength; inverse-variance weights $w$ are capped at 100. 1{,}946
  test spectra; 18{,}844 of 23{,}352 line-by-spectrum windows had
  finite coverage (81\%). $^{\dagger}$Largest 99th-percentile $\chi^2$;
  consistent with the decoder's $32\times$ downsampling limiting
  bright-line resolution rather than a loss-function effect.
  \end{minipage}
\end{table}

\begin{table}[htbp]
  \centering
  \caption{Per-line reconstruction on the SDSS test set
           (pretrained AION encoder).}
  \label{tab:aion}
  \small
  \begin{tabular}{l r r r r r r r}
    \toprule
    Line & $\lambda_{\mathrm{rest}}$ (\AA) & $N$ & Median & Mean
         & 90th pct. & 99th pct. & Median/pix \\
    \midrule
    Mg\,\textsc{ii}  & 2799 & 194   & 9.4  & 10.9  & 18.6  & 34.9   & 0.9 \\
    {}[O\,\textsc{ii}]  & 3727 & 1347  & 14.0 & 50.8  & 52.3  & 837.2  & 1.3 \\
    H$\delta$        & 4103 & 1847  & 9.5  & 29.7  & 19.3  & 133.4  & 0.9 \\
    H$\gamma$        & 4342 & 1841  & 10.5 & 31.3  & 27.0  & 221.7  & 1.0 \\
    H$\beta$         & 4863 & 1826  & 11.5 & 41.1  & 45.4  & 504.4  & 1.0 \\
    {}[O\,\textsc{iii}] & 4960 & 1826  & 9.3  & 30.6  & 22.5  & 345.9  & 0.8 \\
    {}[O\,\textsc{iii}] & 5008 & 1827  & 10.0 & 81.0  & 35.6  & 1318.9\rlap{$^{\dagger}$} & 0.9 \\
    {}[N\,\textsc{ii}]  & 6550 & 1645  & 10.1 & 39.0  & 30.4  & 433.6  & 0.9 \\
    H$\alpha$        & 6565 & 1643  & 15.8 & 168.5 & 180.9 & 2467.7\rlap{$^{\dagger}$} & 1.4 \\
    {}[N\,\textsc{ii}]  & 6585 & 1638  & 12.8 & 52.9  & 64.9  & 481.7  & 1.2 \\
    {}[S\,\textsc{ii}]  & 6718 & 1606  & 9.7  & 44.7  & 36.6  & 467.4  & 0.9 \\
    {}[S\,\textsc{ii}]  & 6733 & 1604  & 9.2  & 40.4  & 29.4  & 530.4  & 0.8 \\
    \midrule
    All lines        &      & 18844 & 10.6 & 54.5  & ---   & ---    & 0.96 \\
    \bottomrule
  \end{tabular}

  \vspace{0.5em}
  \begin{minipage}{0.95\linewidth}
  \footnotesize
  \textit{Notes.} $\chi^2 = \sum (f - \hat{f})^2 \cdot w$ summed over an
  11-pixel window (half-width 5\,px) centered on the redshifted line
  wavelength; inverse-variance weights $w$ are capped at 100. 1{,}946
  test spectra; 18{,}844 of 23{,}352 line-by-spectrum windows had
  finite coverage (81\%). Encoded/decoded through AION's own trained
  quantizer (\texttt{EVAL\_QUANTIZER=True}). $^{\dagger}$Largest
  99th-percentile $\chi^2$; the same two lines are the worst tail for the
  non-quantized codec (Table~\ref{tab:nonquant}), suggesting a shared
  bright-line resolution limit rather than an architecture-specific
  effect.
  \end{minipage}
\end{table}

\begin{table}[htbp]
  \centering
  \caption{Per-line reconstruction on the SDSS test set
           (non-quantized spectrum encoder with extra loss terms).}
  \label{tab:nonquant-extra}
  \small
  \begin{tabular}{l r r r r r r r}
    \toprule
    Line & $\lambda_{\mathrm{rest}}$ (\AA) & $N$ & Median $\chi^2$
         & Mean $\chi^2$ & 90th pct. & 99th pct. & Median/pix \\
    \midrule
    Mg\,\textsc{ii} $\lambda 2799$   & 2799 & 194   & 6.4 & 7.4   & 13.8 & 21.4   & 0.6 \\
    {}[O\,\textsc{ii}] $\lambda 3727$   & 3727 & 1347  & 7.3 & 38.1  & 20.7 & 582.2  & 0.7 \\
    H$\delta$ $\lambda 4103$         & 4103 & 1847  & 6.7 & 11.1  & 15.2 & 81.2   & 0.6 \\
    H$\gamma$ $\lambda 4342$         & 4342 & 1841  & 7.1 & 11.9  & 17.1 & 68.5   & 0.6 \\
    H$\beta$ $\lambda 4863$          & 4863 & 1826  & 7.0 & 18.1  & 18.2 & 84.0   & 0.6 \\
    {}[O\,\textsc{iii}] $\lambda 4960$  & 4960 & 1826  & 6.2 & 22.0  & 15.4 & 108.6  & 0.6 \\
    {}[O\,\textsc{iii}] $\lambda 5008$  & 5008 & 1827  & 6.6 & 72.4  & 17.5 & 1105.4 & 0.6 \\
    {}[N\,\textsc{ii}] $\lambda 6550$   & 6550 & 1645  & 5.2 & 11.0  & 15.3 & 83.7   & 0.5 \\
    H$\alpha$ $\lambda 6565$         & 6565 & 1643  & 8.0 & 120.0 & 73.8 & 2687.3 & 0.7 \\
    {}[N\,\textsc{ii}] $\lambda 6585$   & 6585 & 1638  & 6.0 & 18.8  & 20.2 & 106.4  & 0.5 \\
    {}[S\,\textsc{ii}] $\lambda 6718$   & 6718 & 1606  & 5.6 & 11.4  & 15.3 & 62.1   & 0.5 \\
    {}[S\,\textsc{ii}] $\lambda 6733$   & 6733 & 1604  & 5.6 & 10.5  & 15.4 & 72.0   & 0.5 \\
    \midrule
    All lines                        &      & 18844 & 6.4 & 30.9  & ---  & ---    & 0.58 \\
    \bottomrule
  \end{tabular}
\end{table}

\begin{table}[htbp]
  \centering
  \caption{Per-line reconstruction on the SDSS test set
           (FLARE spectrum encoder with extra loss terms).}
  \label{tab:flare-extra}
  \small
  \begin{tabular}{l r r r r r r r}
    \toprule
    Line & $\lambda_{\mathrm{rest}}$ (\AA) & $N$ & Median & Mean
         & 90th pct. & 99th pct. & Median/pix \\
    \midrule
    Mg\,\textsc{ii}  & 2799 & 194   & 1.7 & 2.5  & 5.4 & 14.7  & 0.2 \\
    {}[O\,\textsc{ii}]  & 3727 & 1347  & 2.2 & 16.2 & 6.7 & 169.5 & 0.2 \\
    H$\delta$        & 4103 & 1847  & 1.6 & 4.5  & 4.6 & 16.5  & 0.1 \\
    H$\gamma$        & 4342 & 1841  & 1.4 & 4.3  & 4.3 & 23.0  & 0.1 \\
    H$\beta$         & 4863 & 1826  & 1.0 & 7.3  & 4.1 & 28.3  & 0.1 \\
    {}[O\,\textsc{iii}] & 4960 & 1826  & 0.9 & 9.8  & 3.5 & 53.6  & 0.1 \\
    {}[O\,\textsc{iii}] & 5008 & 1827  & 0.9 & 39.7 & 4.0 & 224.9 & 0.1 \\
    {}[N\,\textsc{ii}]  & 6550 & 1645  & 0.3 & 4.6  & 1.6 & 63.3  & 0.0 \\
    H$\alpha$        & 6565 & 1643  & 0.5 & 53.2 & 8.1 & 454.9 & 0.0 \\
    {}[N\,\textsc{ii}]  & 6585 & 1638  & 0.3 & 11.2 & 2.0 & 78.2  & 0.0 \\
    {}[S\,\textsc{ii}]  & 6718 & 1606  & 0.3 & 4.6  & 1.0 & 50.5  & 0.0 \\
    {}[S\,\textsc{ii}]  & 6733 & 1604  & 0.2 & 3.8  & 0.8 & 72.1  & 0.0 \\
    \midrule
    All lines        &      & 18844 & 0.7 & 14.3 & --- & ---   & 0.07 \\
    \bottomrule
  \end{tabular}
\end{table}
\begin{table}[htbp]
  \centering
  \caption{Per-line reconstruction on the SDSS test set
           (FLARE spectrum encoder with no extra loss terms).}
  \label{tab:flare-noextra}
  \small
  \begin{tabular}{l r r r r r r r}
    \toprule
    Line & $\lambda_{\mathrm{rest}}$ (\AA) & $N$ & Median & Mean
         & 90th pct. & 99th pct. & Median/pix \\
    \midrule
    Mg\,\textsc{ii}  & 2799 & 194   & 1.6 & 2.4  & 5.4 & 12.7  & 0.1 \\
    {}[O\,\textsc{ii}]  & 3727 & 1347  & 2.0 & 16.3 & 6.6 & 143.3 & 0.2 \\
    H$\delta$        & 4103 & 1847  & 1.5 & 4.4  & 4.3 & 17.2  & 0.1 \\
    H$\gamma$        & 4342 & 1841  & 1.3 & 4.2  & 4.0 & 25.5  & 0.1 \\
    H$\beta$         & 4863 & 1826  & 1.0 & 7.0  & 3.8 & 28.4  & 0.1 \\
    {}[O\,\textsc{iii}] & 4960 & 1826  & 0.8 & 9.6  & 3.4 & 54.1  & 0.1 \\
    {}[O\,\textsc{iii}] & 5008 & 1827  & 0.8 & 39.7 & 3.8 & 222.5 & 0.1 \\
    {}[N\,\textsc{ii}]  & 6550 & 1645  & 0.3 & 4.5  & 1.1 & 63.0  & 0.0 \\
    H$\alpha$        & 6565 & 1643  & 0.4 & 54.0 & 7.5 & 443.8 & 0.0 \\
    {}[N\,\textsc{ii}]  & 6585 & 1638  & 0.3 & 11.1 & 1.7 & 77.9  & 0.0 \\
    {}[S\,\textsc{ii}]  & 6718 & 1606  & 0.2 & 4.5  & 0.9 & 51.2  & 0.0 \\
    {}[S\,\textsc{ii}]  & 6733 & 1604  & 0.2 & 3.8  & 0.8 & 71.8  & 0.0 \\
    \midrule
    All lines        &      & 18844 & 0.6 & 14.3 & --- & ---   & 0.06 \\
    \bottomrule
  \end{tabular}
\end{table}

\begin{table}[htbp]
  \centering
  \caption{Per-line reconstruction on the SDSS test set
           (FLARE spectrum encoder with no extra loss terms).}
  \label{tab:flare-noextra}
  \small
  \begin{tabular}{l r r r r r r r}
    \toprule
    Line & $\lambda_{\mathrm{rest}}$ (\AA) & $N$ & Median & Mean
         & 90th pct. & 99th pct. & Median/pix \\
    \midrule
    Mg\,\textsc{ii}  & 2799 & 194   & 1.6 & 2.4  & 5.4 & 12.7  & 0.1 \\
    {}[O\,\textsc{ii}]  & 3727 & 1347  & 2.0 & 16.3 & 6.6 & 143.3 & 0.2 \\
    H$\delta$        & 4103 & 1847  & 1.5 & 4.4  & 4.3 & 17.2  & 0.1 \\
    H$\gamma$        & 4342 & 1841  & 1.3 & 4.2  & 4.0 & 25.5  & 0.1 \\
    H$\beta$         & 4863 & 1826  & 1.0 & 7.0  & 3.8 & 28.4  & 0.1 \\
    {}[O\,\textsc{iii}] & 4960 & 1826  & 0.8 & 9.6  & 3.4 & 54.1  & 0.1 \\
    {}[O\,\textsc{iii}] & 5008 & 1827  & 0.8 & 39.7 & 3.8 & 222.5 & 0.1 \\
    {}[N\,\textsc{ii}]  & 6550 & 1645  & 0.3 & 4.5  & 1.1 & 63.0  & 0.0 \\
    H$\alpha$        & 6565 & 1643  & 0.4 & 54.0 & 7.5 & 443.8 & 0.0 \\
    {}[N\,\textsc{ii}]  & 6585 & 1638  & 0.3 & 11.1 & 1.7 & 77.9  & 0.0 \\
    {}[S\,\textsc{ii}]  & 6718 & 1606  & 0.2 & 4.5  & 0.9 & 51.2  & 0.0 \\
    {}[S\,\textsc{ii}]  & 6733 & 1604  & 0.2 & 3.8  & 0.8 & 71.8  & 0.0 \\
    \midrule
    All lines        &      & 18844 & 0.6 & 14.3 & --- & ---   & 0.06 \\
    \bottomrule
  \end{tabular}
\end{table}


\end{document}